\documentclass[10pt,letterpaper,twocolumn]{main}
\paperstyle{simple}
\papercolor{black}
\makeatletter
\pretocmd{\sa@printtitle}{\includegraphics[width=0.23\linewidth]{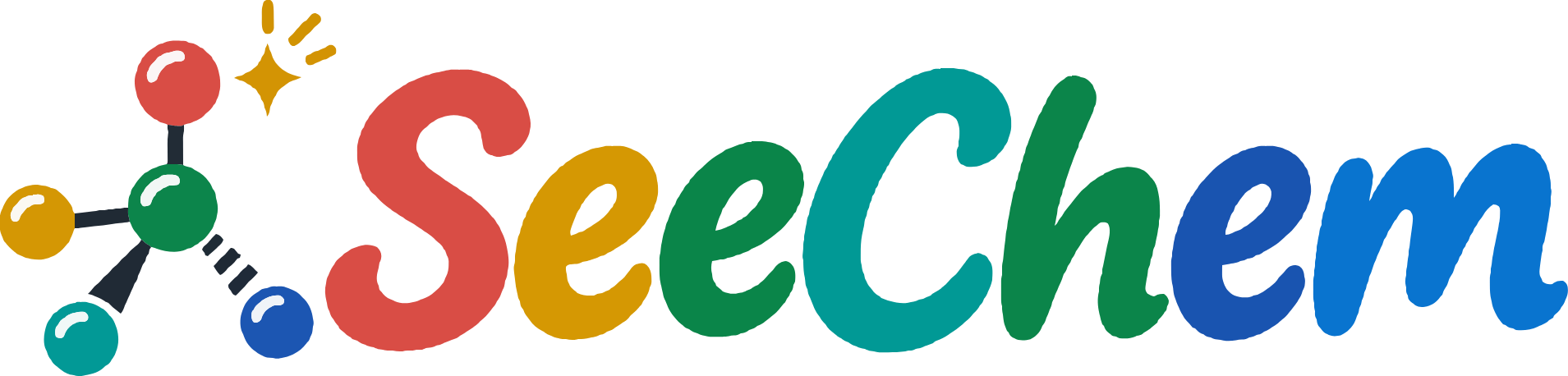}\par
  \smallskip
}{}{\PackageError{SeeChem}{Could not add the project logo}{}}
\makeatother
\usepackage{needspace,multicol}
\newcommand{\revision}[1]{#1}
\newcommand{\revisiontablecolor}{}
\newcommand{\seechemappendix}[1]{\hyperlink{seechem-appendix-#1}{Appendix~#1}}
\title{SeeChem: A Diagnostic Benchmark for 3D Chemical Reasoning in Vision-Language Models}
\author[1,\ast]{Mingxian Li}
\author[1,\ast]{Kun Xiang}
\author[2,\ast,\dagger]{Xiao Dong}
\author[1]{Haoyuan Li}
\author[3]{Zhen-Hua Zhao}
\author[1]{Jingbin Tan}
\author[4]{Terry Jingchen Zhang}
\author[5]{Haiyang Hu}
\author[5]{Yangle Fang}
\author[5]{Kunkun Liu}
\author[5]{Changzheng Zhang}
\author[5,\dagger]{Dandan Tu}
\author[1,6,\dagger]{Xiaodan Liang}
\affiliation[1]{Sun Yat-sen University}
\affiliation[2]{Shandong Normal University}
\affiliation[3]{Nanyang Technological University}
\affiliation[4]{University of Oxford}
\affiliation[5]{Huawei Technologies Co., Ltd.}
\affiliation[6]{Peng Cheng Laboratory}
\contribution[\ast]{These authors contributed equally.}
\contribution[\dagger]{Corresponding author.}
\project{https://seechem.github.io/}
\abstract{Vision-language models (VLMs) have shown promising performance on chemistry tasks involving molecular understanding and scientific reasoning. 
However, existing chemistry benchmarks mainly focus on molecular graphs, 2D structures, spectroscopy, and experimental procedures, leaving 3D molecular reasoning underexplored. 
3D molecular structures encode essential spatial relationships for stereochemistry and reaction geometry, providing a stringent test of whether VLMs can integrate visual perception with chemical knowledge. 
We introduce \textbf{SeeChem}, a diagnostic benchmark for evaluating 3D molecular reasoning in VLMs.
Using shared molecular instances across tasks, SeeChem organizes evaluation into three stages: spatial relation identification, chemical rule application, and integrated chemical reasoning. 
The benchmark covers two categories: stereochemical reasoning, including CIP priority and Re/Si face assignment, and conformational and reaction-geometry reasoning, including torsional preferences, E2 antiperiplanar geometry, and Bürgi--Dunitz attack geometry. 
We evaluate 13 VLMs, including two closed-source and 11 open-source models, and find fragmented 3D molecular reasoning. 
Among open-source models, Qwen3-VL-32B achieves the highest overall accuracy of 25.60\%.
Our stage-wise analysis reveals a hierarchical failure pattern: most reasoning chains fail first during spatial-relation identification, indicating that recovering task-relevant 3D information remains a primary challenge. 
Furthermore, even after correctly identifying spatial relationships and applying chemical rules, integrated reasoning remains substantially more difficult, showing that intermediate judgments do not reliably translate into final conclusions. 
By distinguishing these failure modes, SeeChem moves beyond model ranking to reveal where 3D molecular reasoning breaks down.}
\begin{document}
\maketitle
\begingroup
\renewcommand{\thefootnote}{}
\footnotetext{This paper has been accepted to AAAI 2027.}
\endgroup
\section{Introduction}

In recent years, Vision-Language Models (VLMs) have demonstrated strong capabilities across a wide range of vision-and-language tasks~\cite{li2022blip,chen2024internvl}.
However, it remains unclear whether these models can reason about \textbf{specialized scientific information conveyed primarily through visual structure}.
Chemistry provides a representative setting in which to examine this question.
Traditional chemical AI systems usually rely on structured symbolic or geometric
representations, such as SMILES strings~\cite{wu2018moleculenet},
molecular graphs~\cite{schutt2017schnet},
3D atomic coordinates~\cite{gasteiger2020directional},
and reaction SMILES~\cite{schwaller2019molecular}.
These representations explicitly encode atom types, chemical bonds, or molecular geometry, allowing models to access structural information directly.

\begin{figure}[!b]
    \centering
    \includegraphics[width=\columnwidth]{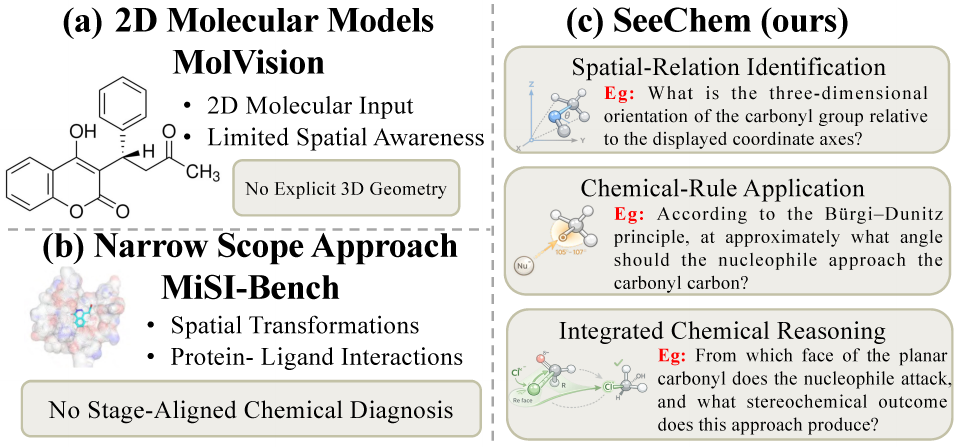}
    \caption{(a) MolVision predicts properties from 2D molecular images and text~\cite{adak2026molvision}.
    (b) MiSI-Bench tests molecular spatial intelligence~\cite{li2025macro}.
    (c) SeeChem aligns spatial identification, rule application, and integrated reasoning on the same molecule to locate failures by stage.}
    \label{fig:motivation}
\end{figure}

However, VLMs face a fundamentally different problem when molecular structures are presented as 2D renderings of 3D conformations.
Before performing chemical reasoning, a VLM must infer task-relevant 3D spatial relationships among atoms from the visual cues encoded in the rendered image.
This 2D-to-3D inference is particularly challenging because depth, spatial relationships, and molecular geometry are represented only implicitly through visual cues.
Consequently, strong performance on conventional tasks using structured molecular representations does not necessarily imply that a model can recover 3D molecular geometry from images and use it for chemical reasoning~\cite{hou2024vision}.

Existing chemical datasets do not directly evaluate this capability.
Most focus on molecular-property prediction, quantum-chemical property modeling, graph learning, or the storage of molecular structures and bioactivity records.
Because these tasks use structured molecular data rather than 2D renderings of 3D molecular structures, they cannot determine whether a VLM can extract spatial relationships from molecular images and apply them to chemical problems.

Beyond this mismatch in input modality, evaluating 3D molecular reasoning requires accounting for the diversity of molecular structures and the distinct forms of reasoning they involve.
Molecules adopt diverse three-dimensional arrangements with different physical and chemical properties, while their conformational stabilities reflect steric and electronic  effects~\cite{eliel1994stereochemistry}.
This diversity calls for a systematic framework that distinguishes different forms of 3D molecular reasoning.
Accordingly, we organize these capabilities into two complementary categories.

The first, \textbf{rule-based stereochemical reasoning}, applies explicit rules, such as the Cahn--Ingold--Prelog (CIP) system, to local spatial arrangements.
The second, \textbf{geometry-based conformational and reaction reasoning}, examines how molecular geometry affects stability and reactivity, including torsional preferences arising from differences in conformational energy~\cite{eliel1994stereochemistry}.
Both require a model to identify the molecular geometry before applying the relevant chemical knowledge.
However, the final answer alone cannot show where a model fails.
The model may misread the geometry, apply the wrong rule, or combine intermediate results incorrectly.
These failures are harder to diagnose when each question uses a different molecule. Together, these limitations motivate a benchmark that can distinguish the sources of reasoning failures, as illustrated in Figure~\ref{fig:motivation}.

To this end, we introduce \textbf{SeeChem}, a diagnostic benchmark for 3D molecular reasoning in VLMs. SeeChem uses \textbf{shared molecular instances} as its basic organizational units, comprising 5,421 questions constructed from 320 molecular parents.
For the same molecule, the questions cover three stages: \textbf{spatial-relation identification}, \textbf{chemical-rule application}, and \textbf{integrated chemical reasoning}.
Rather than treating questions as independent samples, each molecular parent anchors a set of paired questions that share the \textbf{same molecular structure} and \textbf{geometric context}.
The first stage contains 1,580 spatial-relation identification questions and tests whether the model can correctly recognize atoms, functional groups, directions, angles, and other task-relevant spatial relationships from molecular images.
The second stage contains 2,241 chemical-rule application questions and tests whether the model can use the corresponding spatial information to perform substituent ranking, geometry classification, and local chemical judgments.
The third stage contains 1,600 integrated chemical reasoning questions and tests whether the model can combine the paired spatial facts and intermediate chemical judgments to reach a final conclusion about stereochemistry, conformation, or reaction geometry.
Since all three stages use the same molecule, SeeChem can show where the model first makes an error.
Models answer the stage questions independently. Comparing their answers on the same molecule lets us distinguish cases where the first error occurs in a spatial judgment from cases where both intermediate judgments are correct and the final answer still fails.

SeeChem includes two complementary task families and five representative tasks.
The \textbf{stereochemical rule reasoning} family contains CIP priority assignment and Re/Si face assignment, which require VLMs to map local 3D arrangements to formal stereochemical judgments using explicit chemical rules.
The \textbf{conformational and reaction geometry reasoning} family contains torsional preferences, E2 anti-periplanar geometry, and B\"urgi--Dunitz nucleophilic-attack geometry, which require VLMs to relate molecular geometry to conformational stability or reaction constraints.
Despite their different chemical objectives, all five tasks follow the same parent-centered, three-stage organization: task-relevant spatial facts, intermediate chemical judgments, and integrated conclusions are formulated as strictly paired questions using the same molecular instance and local geometric context. This consistent structure enables controlled comparisons across chemical problems and reasoning stages while keeping the answers grounded in verifiable chemical rules or geometric relationships.
These tasks allow us to compare model performance across different chemical problems and different stages of reasoning.

Our contributions are as follows:

\begin{itemize}
    \item We introduce SeeChem, a diagnostic benchmark for 3D molecular reasoning in VLMs. It contains 5,421 questions constructed from 320 molecular instances shared across three evaluation stages and covers five tasks spanning stereochemical, conformational, and reaction-geometry reasoning.

    \item  We evaluate 13 VLMs, including two closed-source models (GPT-5.5 and Gemini 3.6 Flash), five general-purpose open-source models, and six chemistry-specialized open-source models. The results reveal substantial limitations in spatial perception, chemical-rule application, and the integration of intermediate judgments.

    \item We analyze model behavior across tasks and reasoning layers and identify distinct failure patterns in general-purpose and chemistry-specialized VLMs, including task-mode mismatch.
\end{itemize}
 \section{Related Work}

\subsection{Vision--Language Models}

Modern vision--language models typically connect a pretrained visual encoder to a
large language model through a learned alignment module.
LLaVA~\cite{liu2023visual}, for example, maps features from a frozen CLIP encoder~\cite{radford2021learning}
into the embedding space of Vicuna~\cite{chiang2023vicuna} and then applies visual instruction
tuning.
The Qwen-VL family~\cite{wang2024qwen2} progressively broadens image and
video processing capabilities.
Qwen2-VL introduces dynamic-resolution processing and multimodal rotary position
embeddings for text, images, and videos, while Qwen2.5-VL further improves visual
recognition, localization, document parsing, and long-video understanding.

The InternVL family~\cite{chen2024internvl,chen2024far,chen2024expanding,zhu2025internvl3} evolved from a scaled vision--language foundation model into the simpler `ViT--MLP--LLM' chat architecture adopted by later versions.
Successive releases improve the vision encoder, input resolution, training data, model scale, and post-training; InternVL3 also explores test-time scaling.
Together with BLIP-2~\cite{li2023blip}, these models provide broad multimodal perception and reasoning capabilities.
\revision{AtomThink trains multimodal models to reason in atomic steps~\cite{xiang2026atomthink}.}
For molecular images, stereochemical and reaction-geometry judgments depend on both atom and bond recognition and the interpretation of relative 3D arrangements under chemical rules.

\subsection{Chemical Benchmarks}

Existing chemical evaluations span structured molecular learning, text-based problem
solving, and multimodal reasoning.
MoleculeNet~\cite{wu2018moleculenet} provides a common property-prediction benchmark with
curated datasets, recommended splits, metrics, and molecular featurizations.
ChemistryQA~\cite{chemqa} evaluates real-world chemical calculation questions, while
SciBench~\cite{scibench} evaluates college-level problem solving in mathematics,
chemistry, and physics.

\begin{table}[!t]
\centering
\footnotesize
\setlength{\tabcolsep}{1pt}
\begin{tabularx}{\columnwidth}{
    >{\hsize=2.0\hsize\raggedright\arraybackslash}X
    >{\hsize=0.6\hsize\centering\arraybackslash}X
    >{\hsize=0.7\hsize\centering\arraybackslash}X
    >{\hsize=0.9\hsize\centering\arraybackslash}X
    >{\hsize=0.9\hsize\centering\arraybackslash}X
    >{\hsize=0.9\hsize\centering\arraybackslash}X
}
\toprule
\textbf{Benchmark} &
\shortstack{\textbf{3D}\\\textbf{Views}} &
\shortstack{\textbf{Chem.}\\\textbf{Rules}} &
\shortstack{\textbf{Parent}\\\textbf{Aligned}} &
\shortstack{\textbf{Stage}\\\textbf{Diag.}} &
\shortstack{\textbf{Prereq.}\\\textbf{Interv.}} \\
\midrule

ChemVLM
& -- & $*$ & -- & -- & -- \\

3D-MoLM
& $*$ & $*$ & -- & -- & -- \\

ChemVTS-Bench
& $*$ & $*$ & -- & -- & -- \\

MolPuzzle
& -- & $*$ & $*$ & $*$ & -- \\

MiSI-Bench
& $\checkmark$ & $*$ & $*$ & $*$ & -- \\

CrossCheck-Bench
& -- & -- & -- & $\checkmark$ & -- \\

\midrule

\textbf{SeeChem}
& $\checkmark$
& $\checkmark$
& $\checkmark$
& $\checkmark$
& $\checkmark$ \\

\bottomrule
\end{tabularx}

\caption{Design comparison of molecular reasoning benchmarks.
$\checkmark$ indicates full support, $*$ indicates partial support,
and -- indicates no support.}
\label{tab:benchmark_comparison}
\end{table}

\begin{figure*}[!t]
    \centering
    \includegraphics[width=0.99\linewidth]{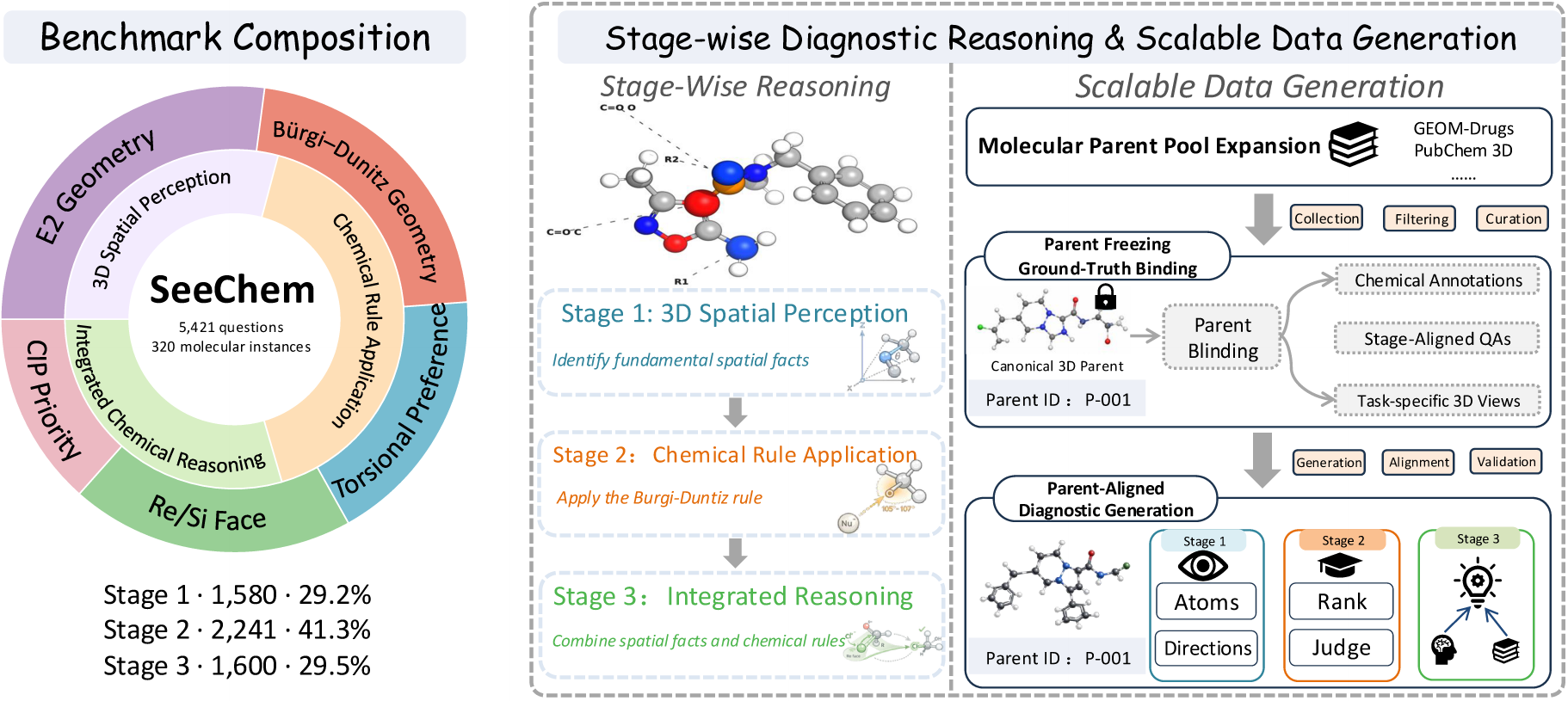}
    \caption{Overview of SeeChem. \textbf{Left:} Benchmark composition across five chemical tasks and three diagnostic stages. \textbf{Middle:} The parent-aligned reasoning chain progresses from spatial relation identification to chemical rule application and integrated chemical reasoning. \textbf{Right:} The data engine expands the molecular parent pool, freezes each selected parent, and binds it to chemical annotations, task-specific rendered views, and stage-aligned question--answer pairs under a shared parent identifier, supporting scalable data generation while preserving cross-stage consistency.}
    \label{fig:overview}
\end{figure*}

ChemVLM~\cite{li2025chemvlm} introduces ChemOCR, MMCR-Bench, and MMChemBench, which
cover molecular-image-to-SMILES conversion, multimodal chemistry questions, molecule
captioning, and property prediction.
BioMol-MQA~\cite{sengupta2025biomol} evaluates retrieval and reasoning over a
multimodal knowledge graph containing text and molecular structures for
polypharmacy-related interactions.

\revision{GeoThinker selectively integrates features from a 3D encoder~\cite{li2026thinkinggeometry}, and GeoThinker-$F$ predicts geometric features within the model~\cite{li2026geothinkerf}.}
3D-MoLM~\cite{li2024towards} equips a language model with a learned 3D molecular
encoder and uses 3D-MoIT for instruction tuning; its evaluation includes
molecule--text retrieval, molecule captioning, and open-text molecular question
answering.
MiSI-Bench~\cite{li2025macro} evaluates molecular spatial intelligence through
tasks ranging from elementary spatial transformations to relational identification.
SeeChem complements these efforts with a matched-instance hierarchy that separately
measures spatial perception, explicit chemical-rule application, and their integration
across stereochemical, conformational, and reaction-geometry tasks.
 \section{SeeChem}
\subsection{Overview of SeeChem}

As illustrated in Figure~\ref{fig:overview}, SeeChem is a diagnostic benchmark for evaluating 3D chemical reasoning from rendered molecular images. It contains 5,421 questions constructed around 320 molecular parents and covers five tasks from two complementary families: rule-based stereochemical reasoning and geometry-based conformational and reaction reasoning. Rather than treating questions as independent samples, SeeChem adopts a parent-aligned three-stage diagnostic protocol: related questions grounded in the same molecular instance assess spatial-relation identification, chemical-rule application, and integrated chemical reasoning, respectively. This organization enables stage-wise comparisons under a shared molecular and geometric context, allowing SeeChem to identify whether an incorrect final prediction originates from spatial misperception, rule misapplication, or failure to integrate intermediate judgments.

\subsection{Data Curation Process}

As illustrated in Figure~\ref{fig:overview}, the SeeChem data construction pipeline consists of four steps: molecular source collection, molecular-parent filtering, 3D molecular instance construction, and benchmark quality assurance.Detailed descriptions of task-specific ground-truth generation procedures and chemical criteria are provided in \seechemappendix{A}.

\subsubsection{Molecular Source Collection}
Following established practices in molecular benchmark construction~\cite{wu2018moleculenet,axelrod2022geom}, we integrate complementary source databases to build SeeChem. Specifically, candidate molecules are collected from GEOM-Drugs and PubChem3D~\cite{axelrod2022geom,bolton2011pubchem3d}. The former provides energy-annotated conformer ensembles for conformational comparisons, while the latter offers broad chemical-space coverage and standardized 3D records for identifying diverse stereochemical and reactive motifs. This synergy balances conformational precision with structural diversity.

\subsubsection{Molecular-Parent Filtering}
Candidate molecules are systematically filtered to ensure high data quality across all five tasks, including CIP priority, Re/Si face, torsional preferences, E2 antiperiplanar geometry, and B\"urgi--Dunitz attack geometry. A molecule qualifies for inclusion only if it possesses the necessary target features, supports deterministically verifiable ground truth, is rendered clearly from optimal viewpoints, and enables a complete parent-centered diagnostic chain. In contrast, structures with geometric ambiguities, incomplete stereochemistry, or rendering artifacts are discarded.

\subsubsection{3D Molecular Instance Construction}

For each retained molecular parent, we standardize its structure and conformer coordinates and used RDKit to compute task-specific chemical and geometric annotations, including stereocenters, CIP priorities, rotatable bonds, and dihedral angles, from which deterministically verifiable gold answers are derived. We then use PyMOL to render standardized 3D molecular images from task-appropriate viewpoints. The molecular structures, RDKit annotations, PyMOL images, and gold answers are linked through unique parent identifiers to ensure consistency and traceability.

\subsubsection{Benchmark Quality Assurance}
Finally, we apply a quality-control protocol at both the parent-selection and release levels. Parent candidates are required to contain an RDKit-readable molecular object~\cite{landrum2025rdkit}, a canonical molecular representation, and at least one 3D conformer, followed by task-specific local-site screening, geometry and visual-separability scoring, and within-task canonical-SMILES deduplication. For the E2 subset, we additionally verify the required leaving group, atom indices, conformer-dihedral records, and antiperiplanar margin. At the release level, we validate unique sample identifiers, exact alignment between benchmark payloads and scoring metadata, source-content hashes, and a common molecular-parent cohort across all three diagnostic stages; parent groups without a corresponding Stage~3 item are excluded.
\revision{A separate panel of 20 chemistry graduate students reviewed 5,436 candidate questions. We removed 15 flagged items: six viewpoint, six wording, and three labeling issues.}
Additional details of the quality-control pipeline, validation procedures, and benchmark consistency checks are described in \seechemappendix{B}.

\subsection{Differences from Existing Benchmarks}

SeeChem differs from prior benchmarks by jointly evaluating chemically grounded reasoning from rendered 3D molecular views and organizing spatial perception, chemical-rule application, and integrated reasoning around shared molecular parents. This parent-aligned design supports instance-level failure localization, while the controlled intermediate judgments associated with Stage~3 questions further test whether final predictions depend on task-relevant chemical information. \revision{Table~\ref{tab:benchmark_comparison} includes ChemVTS-Bench~\cite{huang2025chemvts}, MolPuzzle~\cite{guo2024can}, and CrossCheck-Bench~\cite{tian2026crosscheck}.}
 \section{Experiments}
\label{sec:experiments}

\subsection{Evaluation Details}
\label{sec:evaluation_details}

\paragraph{Evaluated models.}
We evaluate 13 vision--language models (VLMs), including two closed-source models and 11 open-source models. The closed-source models are GPT-5.5 and Gemini 3.6 Flash. The open-source models range from 2.2B to 32B parameters and are divided into two groups according to their intended use. The general-purpose group contains SmolVLM2-2.2B~\cite{marafioti2025smolvlm}, Qwen3-VL-8B~\cite{bai2025qwen3}, InternVL3.5-14B~\cite{wang2025internvl3}, Qwen3.6-27B~\cite{qwen2026qwen36}, and Qwen3-VL-32B~\cite{bai2025qwen3}. The chemistry-specialized group consists of TinyChemVL-4B~\cite{zhao2026tinychemvl}, ChemVLR-7B~\cite{zhao2026chemvlr}, RxnIM-7B~\cite{chen2025towards}, ChemVLM-8B, ChemDFM-X-13B, and ChemVLM-26B~\cite{li2025chemvlm,zhao2024chemdfm}. This selection enables us to compare proprietary systems with open-source VLMs and examine whether domain-specific chemical training translates into stronger capabilities for reasoning over 3D molecular structures.

\paragraph{Evaluation benchmark.}
For a consistent comparison across all 13 models, we report results on the full set of SeeChem, shared by all evaluated systems. The benchmark covers five chemically meaningful tasks: Cahn–Ingold–Prelog (CIP) priority reasoning, Re/Si face assignment, torsion preference, E2 antiperiplanar geometry, and B\"urgi–Dunitz attack geometry. These tasks jointly assess stereochemical reasoning, conformational analysis, stereoelectronic constraints, and reaction-trajectory understanding.

SeeChem organizes its related questions into three reasoning stages.
Stage~1 evaluates whether models can identify atoms, functional groups, and task-relevant local spatial relations from molecular images.
Stage~2 requires models to apply chemical rules to locally perceived structures.
Stage~3 evaluates whether models can integrate multiple visual observations and chemical judgments to produce a composite conclusion.
The full set contains 1,580 Stage~1 questions, 2,241 Stage~2 questions, and 1,600 Stage~3 questions.

\paragraph{Inference protocol.}
All models receive the same task instructions, molecular images, and answer requirements. For open-source models, we use the same benchmark-specific prompt while following each model's native input formatting and official image-processing pipeline. Closed-source models are evaluated through their corresponding multimodal interfaces. Each model is evaluated in a zero-shot setting without demonstrations or benchmark-specific fine-tuning. Model outputs are generated independently for every question, and no information from other benchmark samples is provided during inference.The complete evaluation prompts, output formats, and inference settings are provided in \seechemappendix{C}.

\paragraph{Evaluation metric.}
We report strict accuracy by task and stage, with overall accuracy computed across all 5,421 items using the reconstructed counts in Table~\ref{tab:seechem_detailed_results}. An item counts as correct when the response meets the output specification and every required field matches the reference. \revision{Uniform guessing scores 25\% on the 2,509 four-choice items. In a separate output replay, format or structure violations occurred in 0.76\% of nonempty GPT-5.5 responses and 3.58\% of nonempty Qwen3-VL-32B responses.}

\begin{table*}[!t]
\centering
\definecolor{navyblue}{HTML}{0071BC}

\small
\setlength{\tabcolsep}{4pt}
\begin{tabularx}{\textwidth}{@{}>{\raggedright\arraybackslash}p{.18\textwidth}>{\centering\arraybackslash}p{.065\textwidth}>{\centering\arraybackslash}p{.105\textwidth}*{9}{>{\centering\arraybackslash}X}@{}}
\toprule

\multirow{2}{*}{\textbf{Model}}
& \multirow{2}{*}{\textbf{Size}}
& \multirow{2}{*}{\textbf{Type}}
& \multicolumn{3}{c}{\textbf{CIP}}
& \multicolumn{3}{c}{\textbf{Re/Si}}
& \multicolumn{3}{c}{\textbf{TP}}
\\

\cmidrule(lr){4-6}
\cmidrule(lr){7-9}
\cmidrule(lr){10-12}

&&&
S1 & S2 & S3 &
S1 & S2 & S3 &
S1 & S2 & S3
\\

\midrule

\rowcolor{black!8}
\multicolumn{12}{l}{\textit{\textbf{Closed-source model}}}\\

GPT-5.5
& -- & Closed
& 48.59 & 33.88 & 22.00
& 55.65 & 41.07 & 28.82
& 50.75 & 42.46 & 23.21
\\

Gemini 3.6 Flash
& -- & Closed
& 29.93 & 38.74 & 26.60
& 26.49 & 27.78 & 7.94
& 27.61 & 33.18 & 24.64
\\

\midrule

\rowcolor{black!8}
\multicolumn{12}{l}{
    \textit{\textbf{General-purpose open-source models}}
}\\

SmolVLM2-2.2B
& 2.2B & General
& 19.96 & 11.79 & 9.80
& 26.07 & 18.85 & 4.12
& 17.54 & 16.22 & 13.57
\\

Qwen3-VL-8B
& 8B & General
& 30.94 & 21.32 & 10.80
& 20.83 & 13.02 & 7.35
& 25.37 & 18.27 & 15.71
\\

InternVL3.5-14B
& 14B & General
& 38.32 & 20.11 & 17.00
& 30.06 & \cellcolor{navyblue!20}27.18 & 8.82
& 24.25
& \cellcolor{navyblue!20}23.64
& \cellcolor{navyblue!20}19.64
\\

Qwen3.6-27B
& 27B & General
& 30.74 & 21.68
& \cellcolor{navyblue!20}19.20
& \cellcolor{navyblue!20}30.36
& 25.79
& \cellcolor{navyblue!20}10.59
& 25.75 & 20.84 & 17.86
\\

Qwen3-VL-32B
& 32B & General
& \cellcolor{navyblue!20}39.56
& \cellcolor{navyblue!20}29.67
& 17.60
& 27.38 & 23.13 & 8.24
& \cellcolor{navyblue!20}31.72
& 22.92 & 16.79
\\

\midrule

\rowcolor{black!8}
\multicolumn{12}{l}{
    \textit{\textbf{Chemistry-specialized open-source models}}
}\\

TinyChemVL-4B
& 4B & Specialized
& 9.72 & 5.89 & 4.80
& 7.63 & 4.18 & 2.15
& 7.75 & 6.71 & 2.67
\\

ChemVLR-7B
& 7B & Specialized
& 10.72 & 7.60 & 3.63
& 13.38 & 7.79 & 5.57
& 12.52 & 7.51 & 5.96
\\

RxnIM-7B
& 7B & Specialized
& 10.80 & 4.40 & 1.20
& 15.60 & 10.79 & 7.84
& 12.61 & 9.02 & 7.36
\\

ChemVLM-8B
& 8B & Specialized
& 18.36 & 14.54 & 11.40
& 17.56 & 12.84 & 5.88
& 17.54 & 15.99
& \cellcolor{navyblue!20}13.93
\\

ChemDFM-X-13B
& 13B & Specialized
& 22.16 & 18.39
& \cellcolor{navyblue!20}13.60
& 28.15
& \cellcolor{navyblue!20}20.04
& \cellcolor{navyblue!20}13.24
& 19.03 & 13.67 & 10.71
\\

ChemVLM-26B
& 26B & Specialized
& \cellcolor{navyblue!20}28.36
& \cellcolor{navyblue!20}21.98
& 12.00
& \cellcolor{navyblue!20}29.31
& 16.27 & 11.47
& \cellcolor{navyblue!20}24.18
& \cellcolor{navyblue!20}17.15
& 6.79
\\

\bottomrule
\end{tabularx}
\par

\setlength{\tabcolsep}{4pt}
\begin{tabularx}{\textwidth}{@{}>{\raggedright\arraybackslash}p{.18\textwidth}>{\centering\arraybackslash}p{.065\textwidth}>{\centering\arraybackslash}p{.105\textwidth}*{7}{>{\centering\arraybackslash}X}@{}}

\toprule

\multirow{2}{*}{\textbf{Model}}
& \multirow{2}{*}{\textbf{Size}}
& \multirow{2}{*}{\textbf{Type}}
& \multicolumn{3}{c}{\textbf{E2}}
& \multicolumn{3}{c}{\textbf{BD}}
& \multirow{2}{*}{\textbf{Avg.}}
\\

\cmidrule(lr){4-6}
\cmidrule(lr){7-9}

&&&
S1 & S2 & S3 &
S1 & S2 & S3 &
\\

\midrule

\rowcolor{black!8}
\multicolumn{10}{l}{\textit{\textbf{Closed-source model}}}\\

GPT-5.5
& -- & Closed
& 52.12 & 42.05 & 25.00
& 53.37 & 40.18 & 19.44
& 38.59
\\

Gemini 3.6 Flash
& -- & Closed
& 57.00 & 44.88 & 21.67
& 27.40 & 29.91 & 25.00
& 30.60
\\

\midrule

\rowcolor{black!8}
\multicolumn{10}{l}{
    \textit{\textbf{General-purpose open-source models}}
}\\

SmolVLM2-2.2B
& 2.2B & General
& 25.41 & 19.19 & 5.00
& 21.15 & 12.61 & 7.78
& 15.40
\\

Qwen3-VL-8B
& 8B & General
& 34.53 & 15.29 & 12.67
& 26.92
& \cellcolor{navyblue!20}16.98
& 11.11
& 18.54
\\

InternVL3.5-14B
& 14B & General
& 34.30 & 20.31 & 17.33
& 23.56 & 14.90 & 9.44
& 22.52
\\

Qwen3.6-27B
& 27B & General
& 42.87 & 22.70 & 19.00
& 24.52 & 14.02 & 11.11
& 22.82
\\

Qwen3-VL-32B
& 32B & General
& \cellcolor{navyblue!20}49.54
& \cellcolor{navyblue!20}26.19
& \cellcolor{navyblue!20}23.67
& \cellcolor{navyblue!20}37.67
& 16.95
& \cellcolor{navyblue!20}11.67
& \cellcolor{navyblue!20}25.60
\\

\midrule

\rowcolor{black!8}
\multicolumn{10}{l}{
    \textit{\textbf{Chemistry-specialized open-source models}}
}\\

TinyChemVL-4B
& 4B & Specialized
& 9.39 & 6.68 & 3.67
& 7.69 & 5.56 & 3.89
& 5.96
\\

ChemVLR-7B
& 7B & Specialized
& 18.63 & 10.74 & 5.92
& 12.26 & 7.28 & 6.52
& 8.82
\\

RxnIM-7B
& 7B & Specialized
& 0.98 & 1.09 & 0.67
& 13.48 & 9.17 & 2.78
& 6.99
\\

ChemVLM-8B
& 8B & Specialized
& \cellcolor{navyblue!20}28.99
& 8.28 & 5.00
& 21.63 & 18.48 & 9.44
& 14.43
\\

ChemDFM-X-13B
& 13B & Specialized
& 18.89 & 9.59 & 7.67
& 24.52 & 13.20
& \cellcolor{navyblue!20}11.67
& 16.34
\\

ChemVLM-26B
& 26B & Specialized
& 24.76
& \cellcolor{navyblue!20}18.20
& \cellcolor{navyblue!20}13.33
& \cellcolor{navyblue!20}28.75
& \cellcolor{navyblue!20}21.99
& 10.56
& \cellcolor{navyblue!20}19.06
\\

\bottomrule
\end{tabularx}

\caption{
Detailed performance comparison on the complete SeeChem benchmark.
We report strict accuracy (\%) for each reasoning layer of each
chemical task.
Avg.\ is the number of correct answers divided by 5,421, expressed as a percentage.
\textbf{CIP}: Cahn--Ingold--Prelog priority;
\textbf{Re/Si}: Re/Si face assignment;
\textbf{TP}: torsion preference;
\textbf{E2}: antiperiplanar geometry;
\textbf{BD}: B\"urgi--Dunitz geometry.
Shading highlights the best results within each open-source model group.
}
\label{tab:seechem_detailed_results}
\end{table*}

\subsection{Main Results}
\label{sec:main_results}

The main results are presented in Table~\ref{tab:seechem_detailed_results}. We draw the following observations.

\noindent\textbf{1) SeeChem remains challenging even for advanced multimodal models.}
GPT-5.5 achieves the highest overall accuracy of 38.59\%, while Gemini 3.6 Flash reaches 30.60\%. Among open-source models, the strongest model, Qwen3-VL-32B, achieves an overall accuracy of 25.60\%, leaving a gap of 12.99 percentage points from GPT-5.5. No evaluated model exceeds 40\% average accuracy. These results indicate that recognizing molecular components from rendered images is insufficient; successful 3D chemical reasoning additionally requires models to recover spatial relationships, apply task-specific chemical rules, and integrate the resulting judgments into a complete answer.

\noindent\textbf{2) Spatial grounding remains the primary bottleneck, while integrated reasoning remains challenging.}
Performance generally decreases from spatial-relation identification to integrated chemical reasoning. For example, GPT-5.5 achieves higher performance on Stage~1 and Stage~2 than on Stage~3, with its per-question accuracy dropping from 51.77\% at Stage~1 to 23.94\% at Stage~3. For Gemini 3.6 Flash, per-question accuracy drops from 33.73\% at Stage~1 to 21.19\% at Stage~3. This pattern shows that locally correct perception or chemical-rule application does not reliably translate into a correct final conclusion. The stage-wise evaluation therefore reveals a compositional reasoning bottleneck that cannot be identified from aggregate accuracy alone.

\noindent\textbf{3) Chemistry-specific training objectives leave gaps in 3D visual reasoning capability.}
Chemistry-specialized VLMs are optimized for domain-specific objectives, including molecular recognition and structure transcription~\cite{li2025chemvlm}, and reaction prediction~\cite{chen2025towards,schwaller2019molecular}. These objectives enable models to acquire substantial chemical knowledge and structured representations, but they provide limited supervision for recovering three-dimensional spatial information from molecular images and aligning visual observations with chemical principles. As a result, chemistry specialization alone does not guarantee reliable 3D molecular reasoning, indicating that domain knowledge must be complemented with robust visual-spatial grounding and multi-stage reasoning capabilities.

The performance variation across tasks further reflects their distinct reasoning requirements. CIP priority and Re/Si assignment require models to understand stereochemical ordering and local spatial orientation, while torsion preference depends on conformational comparison. E2 antiperiplanar geometry and B\"urgi--Dunitz attack geometry additionally involve stereoelectronic constraints and reaction trajectory analysis. The absence of a universally dominant model across these tasks suggests that current VLMs acquire different components of 3D chemical reasoning unevenly.

Overall, these results demonstrate that the limitations of current VLMs do not arise solely from recognizing molecular structures or recalling chemical rules. Instead, the primary challenge lies in reliably connecting visual perception, chemical knowledge, and intermediate reasoning processes to produce coherent chemical conclusions.

\paragraph{\revision{Human baseline.}}
\revision{Twenty chemistry graduate students answered the same 5,421 questions with the same inputs as the models. At least three students answered each item (majority vote, Fleiss' $\kappa=0.82$). Table~\ref{tab:human_reference} reports the resulting stage accuracies.}

\begin{table}[t]
\centering
\small
\revisiontablecolor
\begin{tabular*}{\columnwidth}{@{\extracolsep{\fill}}lccc@{}}
\toprule
\textbf{Scoring} & \textbf{Stage 1} & \textbf{Stage 2} & \textbf{Stage 3} \\
\midrule
Majority vote & 95.19 & 92.59 & 85.38 \\
\bottomrule
\end{tabular*}
\caption{\revision{Human accuracy (\%) under majority voting.}}
\label{tab:human_reference}
\end{table}

\paragraph{\revision{Input comparison.}}
\revision{In a separate evaluation on 699 Stage~2 and 480 Stage~3 items, images scored higher than SMILES or question text alone for both tested models (Table~\ref{tab:input_comparison}).}

\begin{table}[t]
\centering
\small
\revisiontablecolor
\begin{tabular*}{\columnwidth}{@{\extracolsep{\fill}}lcccc@{}}
\toprule
\textbf{Model} & \textbf{Stage} & \textbf{Text} & \textbf{SMILES} & \textbf{Image} \\
\midrule
GPT-6-Sol & S2 & 24.03 & 45.06 & 46.07 \\
           & S3 & 14.58 & 27.92 & 30.83 \\
\midrule
Qwen3-VL-32B & S2 & 27.04 & 34.05 & 38.05 \\
              & S3 & 22.08 & 23.96 & 25.00 \\
\bottomrule
\end{tabular*}
\caption{\revision{Accuracy (\%) by input modality on the sampled items.}}
\label{tab:input_comparison}
\end{table}

\revision{At 0, 3, and 5 shots, strict accuracy was 35.55\%, 35.81\%, and 35.75\% for GPT-6-Sol, and 35.29\%, 33.46\%, and 35.16\% for Qwen3-VL-32B.}

\section{Diagnosing Failures in 3D Chemical Reasoning}

\begin{figure}[t]
    \centering
    \includegraphics[width=0.95\linewidth]{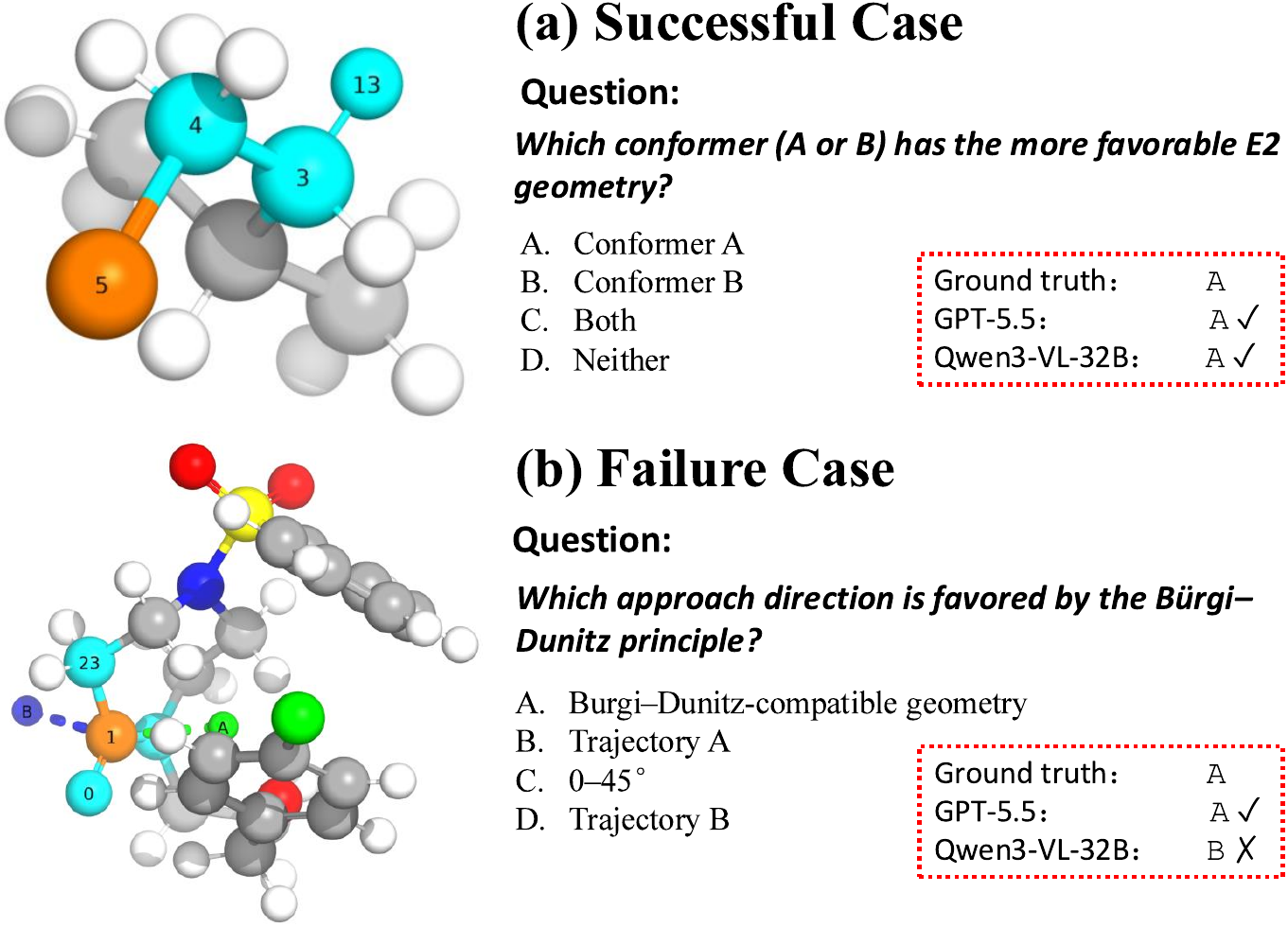}
    \caption{
Qualitative examples of successful and failed 3D molecular reasoning.
The cases show correct predictions and representative failure patterns, including spatial grounding errors and failures in integrating intermediate chemical judgments.
}
    \label{fig:case}
\end{figure}

We compare GPT-5.5 and Gemini 3.6 Flash using parent-aligned diagnostic chains.
Table~\ref{tab:frontier_failure} summarizes earliest failures on parent-aligned chains. GPT-5.5 first fails at Stage~1 in 67.05\% of chains and at Stage~2 in 27.65\%, and solves 0.63\%. Gemini 3.6 Flash first fails at Stage~1 in 76.39\% of chains and solves 6.31\%. Stage~3 Re/Si face assignment accuracies are 28.82\% and 7.94\%, respectively. Figure~\ref{fig:case} illustrates successful chains and failures in grounding spatial observations or integrating them with chemical principles. \seechemappendix{E} describes chain construction and the earliest-failure protocol.

\begin{table}[t]
\centering
\small
\setlength{\tabcolsep}{1mm}
\begin{tabular*}{\columnwidth}{@{\extracolsep{\fill}}lcccc@{}}
\toprule
\textbf{Model}
& \textbf{Stage 1}
& \textbf{Stage 2}
& \textbf{Stage 3}
& \textbf{Solved}
\\
\midrule

GPT-5.5
& 67.05
& 27.65
& 4.67
& 0.63
\\

Gemini 3.6 Flash
& 76.39
& 15.28
& 2.02
& 6.31
\\

\midrule

Open-source average
& 85.1
& 10.2
& 2.5
& 2.3
\\

\bottomrule
\end{tabular*}

\caption{
Distribution (\%) of earliest observed failures on valid parent-aligned diagnostic chains.
The table compares frontier closed-source VLMs with the average performance of 11 open-source VLMs.
Each chain is assigned to the earliest failed stage or the fully solved category.
}
\label{tab:frontier_failure}
\end{table}

Across 11 open-source VLMs, Stage~1 is the first failed stage in 85.1\% of chains on average, and 2.3\% of chains are fully solved. Substantial early failures persist even for Qwen3-VL-32B, the strongest open-source model.

\paragraph{\revision{Serial and viewpoint evaluations.}}
\revision{On 95 chains, passing each answer to the next stage increased full-chain accuracy from 13.68\% to 18.95\% for GPT-6-Sol and from 14.74\% to 23.16\% for Qwen3-VL-32B. In a separate test on 200 derived items, camera rotations of $\pm15^{\circ}$ shifted accuracy by $-4.25$ to $+2.50$ percentage points across models and stages. The paired 95\% intervals included zero.}

\subsection{Implications for Multimodal Chemical Reasoning}

Our findings suggest that chemistry specialization alone is insufficient for reliable 3D molecular reasoning. Domain-specific pretraining on chemical texts, molecular representations, and reaction data builds chemical knowledge, but models can struggle to ground it in molecular images, recover 3D spatial relations, and apply chemical rules to visual evidence.

Training with 3D-aware representations, multi-view supervision, and explicit intermediate targets may improve the connection between geometry and chemical principles. At inference time, molecular informatics tools, geometry analysis, and symbolic chemistry engines can provide external validation and support knowledge-guided reasoning.
 \section{Limitations}

Although SeeChem provides a systematic evaluation framework for 3D molecular reasoning in vision-language models, several limitations remain. First, SeeChem covers a representative subset of stereochemical, conformational, and reaction-geometry tasks rather than the full spectrum of chemical reasoning. Second, rendered molecular images provide controlled evaluation settings but cannot fully capture real-world chemical information, such as dynamic behavior, solvent effects, and experimental context. \section{Conclusion}
We present \textbf{SeeChem}, a diagnostic benchmark for evaluating 3D chemical reasoning in vision--language models. SeeChem comprises 5,421 questions built around 320 shared molecular instances, covering five stereochemical, conformational, and reaction-geometry tasks across three stages: spatial-relation identification, chemical-rule application, and integrated chemical reasoning. Evaluating 13 VLMs, including two closed-source and 11 open-source models, we reveal substantial limitations in 3D molecular reasoning, particularly when integrating spatial observations with chemical rules. Our parent-aligned diagnostic analysis identifies the earliest failure along each reasoning chain, showing that spatial-relation identification is the dominant bottleneck and that few chains are fully solved. 
\section*{Acknowledgments}
\begin{samepage}
This work was supported by the National Key Research and Development Program of China (2024YFE0203100), the Scientific Research Innovation Capability Support Project for Young Faculty (No.~ZYGXQNJSKYCXNLZCXM-I28), the National Natural Science Foundation of China (NSFC) under Grant No.~62476293, the Shenzhen Science and Technology Program (Grant No.~QNXMA20250701093544048), the Major Key Projects of PCL under Grant PCL2025A12-2, and the General Embodied AI Center of Sun Yat-sen University.
\par
\end{samepage}

\needspace{6\baselineskip}
\bibliographystyle{unsrtnat}
\bibliography{references}
\clearpage
\hypertarget{seechem-appendix-A}{}

\section{Appendix A. Details of SeeChem Benchmark Construction}
\label{app:appendix_a}

\subsection{A.1 Definition of the Three Reasoning Stages}
\label{app:appendix_a_1}
SeeChem proposes a parent-aligned three-stage framework to diagnose distinct components of 3D chemical reasoning. SeeChem organizes related questions around the same molecular parent and task-relevant geometric context. The three stages correspond to the progressive capabilities required to solve a 3D chemical problem: extracting spatial evidence from a rendered molecular image, applying the relevant chemical rules to the identified structure, and integrating multiple intermediate judgments into a final chemical conclusion. Therefore, the stages represent functionally distinct reasoning components.

\subsubsection{Stage 1: Spatial-Relation Identification.}
Stage~1 evaluates whether a model can recover task-relevant spatial information from a rendered molecular image of a 3D structure. Depending on the chemical task, this information may include the identities and apparent locations of relevant atoms or functional groups, the relative directions of substituents, dihedral relationships, or the orientation of a nucleophile relative to an electrophilic center. Questions at this stage focus on visual grounding and spatial perception from image observations, which provide the necessary evidence for subsequent chemical reasoning without requiring the model to produce the complete final chemical conclusion.

\subsubsection{Stage 2: Chemical-Rule Application.}
Stage~2 evaluates whether a model can apply an appropriate chemical rule or geometric criterion to a local molecular configuration. Such judgments include ranking substituents according to the Cahn--Ingold--Prelog(CIP) sequence rules, determining whether two bonds satisfy an anti-periplanar relationship, comparing task-relevant conformational arrangements, or assessing whether an attack trajectory is compatible with Bürgi--Dunitz geometry. This stage therefore examines whether the model can transform the relevant structural and spatial evidence into an intermediate chemical judgment.

\subsubsection{Stage 3: Integrated Chemical Reasoning.}
Stage~3 evaluates whether a model can combine multiple spatial facts and intermediate chemical judgments to reach an integrated conclusion. Depending on the task, this stage involves stereochemical assignment, conformational preference, elimination geometry, or a favored reaction-approach pathway. Correct performance at this stage requires more than recognizing an isolated spatial relation or applying a single local rule: the model must coordinate the task-relevant prerequisites within the same molecular and geometric context to produce a complete and chemically consistent answer.

\subsection{A.2 Task-Specific Instantiation of the Three Stages}
\subsubsection{CIP priority ranking.}
The CIP task requires the model to determine the complete priority order of the four substituents attached to a designated center. Stage~1 evaluates whether the model can identify the target center, the directly attached atoms, and the local connectivity required for subsequent comparison, including relevant multiple-bond and isotopic information when present. Stage~2 evaluates whether the model can apply the local CIP comparison rules, including atomic-number comparison, recursive layer-by-layer comparison, equivalent duplicate-atom treatment for multiple bonds, and mass-number comparison for isotopes. Stage~3 evaluates whether the model can integrate the resulting local or pairwise comparisons into a complete substituent ranking from highest to lowest.
\subsubsection{Re/Si face assignment.}
The Re/Si task focuses on identifying whether a specified face of a trigonal planar center corresponds to the Re or Si designation. Stage~1 evaluates the model’s ability to locate the target planar center, recognize the three directly attached substituents, and interpret their spatial arrangement from the indicated viewing direction. Stage~2 focuses on correct application of CIP priority rules to rank the substituents and to determine the direction of the ordering of 1, 2, and 3, distinguishing between clockwise and counterclockwise ordering. Stage~3 assesses the model’s capacity to integrate the established priority ranking with the viewing perspective in order to assign the face as Re or Si.
\subsubsection{Torsional conformational preference.}
The torsional preference task evaluates whether a model can reason about conformational differences arising from rotations around rotatable bonds. Stage 1 examines whether the model can identify the task-relevant geometric information from the rendered molecular structure, including the rotatable bond, the involved substituent orientations, and the corresponding dihedral relationship between molecular fragments. Stage 2 evaluates whether the model can apply conformational principles to the identified geometry, including the assessment of torsional strain and the relative stability of different conformational arrangements. Stage 3 assesses whether the model can integrate the perceived geometric information and conformational judgments to compare candidate conformers and determine the preferred molecular structure.
\subsubsection{E2 antiperiplanar geometry.}
The E2 antiperiplanar geometry task evaluates whether a model can identify and reason about the stereoelectronic requirements governing elimination reactions. Stage 1 examines whether the model can extract the relevant geometric information from the molecular image, including the leaving group, the adjacent carbon framework, the candidate C--H bond, and their relative spatial arrangement. Stage 2 evaluates whether the model can apply the antiperiplanar geometric criterion to determine whether the required bond alignment is satisfied, particularly by assessing the dihedral relationship between the breaking C--H bond and the leaving group bond. Stage 3 assesses whether the model can integrate the identified geometric constraints with the elimination requirement to compare candidate conformations and determine the structure with the favored E2 reaction geometry.
\subsubsection{Bürgi--Dunitz approach geometry.}
The Bürgi--Dunitz approach geometry task evaluates whether a model can reason about the spatial requirements of nucleophilic addition to carbonyl groups. Stage 1 examines whether the model can identify the task-relevant geometric elements from the molecular image, including the carbonyl center, the nucleophile position, and candidate approach trajectories relative to the reactive site. Stage 2 evaluates whether the model can apply the Bürgi--Dunitz geometric principle to assess the compatibility of an approach direction with the preferred attack angle and orientation. Stage 3 assesses whether the model can combine the identified spatial relationship and reaction-geometry constraints to determine the favored nucleophilic attack pathway.

\subsection{A.3 Ground-Truth Generation and Diagnostic Chain Construction}

\subsubsection{Molecular Parent Collection and Filtering}

SeeChem constructs its benchmark around molecular parents rather than independently sampled questions. Candidate molecular structures are collected from complementary molecular sources, including GEOM-Drugs and PubChem3D, to provide diverse chemical structures and three-dimensional conformational information. Candidate molecules are filtered according to general quality requirements, including valid molecular representations, canonical structures, and available 3D conformers.

Task-specific filtering is then applied to identify molecular parents suitable for each reasoning task. Selected structures must contain chemically meaningful motifs, such as stereocenters for CIP reasoning, planar configurations for Re/Si assignment, suitable rotatable bonds for torsional analysis, and reaction-relevant geometries for E2 and Bürgi--Dunitz reasoning. The retained molecular parents serve as the shared structural basis for subsequent diagnostic question construction.

\subsubsection{3D Molecular Instance Construction and Gold-standard Generation}

For each selected molecular parent, SeeChem constructs a standardized three-dimensional molecular instance before generating benchmark questions. RDKit is used to process molecular structures, recover atom-level information, and compute task-specific chemical and geometric annotations. Based on these verified 3D structures, PyMOL is used to generate standardized molecular renderings as visual inputs for vision-language models.

The generated gold standards are derived from molecular structures, geometric relationships, and chemical rules. Specifically, task-specific annotations provide deterministic labels for stereochemical assignment, torsional geometry, elimination geometry, and nucleophilic attack geometry. This automated annotation process based on structural and chemical information also provides a scalable foundation for future benchmark expansion. Molecular structures, annotations, rendered images, and answer labels are linked through unique parent identifiers to ensure consistency between visual inputs and chemical ground truth.

\subsubsection{Parent-aligned Diagnostic Question Construction}

Instead of generating independent questions, SeeChem constructs parent-aligned diagnostic chains in which multiple questions share the same molecular parent, geometric context, and task-specific annotations. For each parent, questions are organized into three reasoning stages: spatial-relation identification, chemical-rule application, and integrated chemical reasoning.

Stage 1 evaluates whether models can recover task-relevant spatial information from molecular images. Stage 2 evaluates whether models can apply corresponding chemical rules based on the identified structures. Stage 3 evaluates whether models can combine spatial observations and chemical judgments to reach final conclusions. This design enables failure localization by identifying the earliest stage where reasoning breaks down.

\subsubsection{Solvability Validation and Quality Control}

To ensure reliable evaluation of model reasoning capability, SeeChem performs multi-level solvability validation before release. At the molecular level, we verify structural consistency by checking molecular identity, atom indexing, connectivity, and 3D conformer availability. At the chemical level, task-specific validators independently recompute gold annotations, including stereochemical assignments, geometric relationships, dihedral configurations, and reaction-geometry constraints. Samples with undefined stereochemical labels, degenerate spatial configurations, or inconsistent chemical annotations are rejected or corrected.

At the question level, SeeChem validates the alignment between rendered images, molecular annotations, and diagnostic chains. Spatial validators check whether task-relevant atoms, bonds, and geometric relationships are distinguishable from the generated views, while reasoning-chain validation ensures consistency between Stage 1 spatial evidence, Stage 2 chemical judgments, and Stage 3 integrated conclusions. Only questions passing structural, chemical, spatial, and diagnostic consistency checks are included in the final benchmark release.
 \clearpage
\hypertarget{seechem-appendix-B}{}
\section{Appendix B. Benchmark Quality Assurance and Validation}
\subsection{B.1 Parent-level Validation}
Candidate molecular parents are first filtered according to structural validity and task suitability. Each candidate is required to contain a valid RDKit-readable molecular object, a canonical molecular representation, and at least one three-dimensional conformer. We further apply task-specific local-site screening, geometry evaluation, visual-separability assessment, and within-task molecular deduplication to ensure that retained molecular parents contain reliable and interpretable 3D structures.

Structures with incomplete stereochemical information, geometric ambiguity, or rendering artifacts are excluded before benchmark generation.
\subsection{B.2 Chemical Annotation Validation}

To ensure that benchmark answers are grounded in chemically meaningful structures and rules, SeeChem performs task-specific validation of chemical and geometric annotations. For each retained molecular parent, RDKit is used to compute structural and geometric descriptors, including stereocenters, CIP priorities, rotatable bonds, and dihedral angles, from which deterministically verifiable gold answers are derived.

The generated annotations are validated through task-specific chemical checks and consistency verification across the five benchmark tasks. For stereochemical reasoning, validation verifies whether the generated annotations are consistent with RDKit-derived molecular properties, including stereocenter identification, CIP priority assignment based on atomic connectivity, and Re/Si face determination based on three-dimensional molecular coordinates. For geometry-based reasoning, the validation procedure compares task-specific geometric annotations with the corresponding molecular coordinates, including dihedral-angle calculations for torsional relationships, hydrogen--leaving group alignment for E2 antiperiplanar configurations, and attack-angle measurements for Bürgi--Dunitz geometries. Samples with ambiguous chemical interpretations, inconsistent annotations, or unreliable geometric configurations are excluded before final benchmark release.
\subsection{B.3 Rendering and Spatial Quality Control}

Since SeeChem evaluates vision-language models from rendered molecular images, the consistency between molecular structures and visual representations is explicitly controlled. For each molecular parent, standardized three-dimensional molecular images are generated using PyMOL from the validated molecular structures and task-specific viewpoints.

The rendering process is evaluated based on structural correspondence and spatial distinguishability criteria. The correspondence between molecular instances and rendered images is verified through unique parent identifiers, atom indexing, and the underlying three-dimensional coordinates to ensure that each image accurately represents the validated molecular conformer. Task-specific viewpoints are assessed according to the visibility of relevant atoms, bonds, and molecular fragments required for each reasoning task, ensuring that critical geometric relationships are preserved in the rendered views. Spatial distinguishability is further evaluated using geometric descriptors, including interatomic distances, bond orientations, and dihedral relationships, to remove cases where task-relevant structures cannot be reliably identified from the images.

These quality-control procedures reduce the influence of rendering artifacts, occlusion, or insufficient visual separation on benchmark evaluation and improve the reliability of 3D molecular reasoning assessment.
\subsection{B.4 Release-level Benchmark Consistency Checks}

Before final release, SeeChem performs benchmark-level consistency checks to verify the integrity of all released components and maintain reproducibility. The validation covers sample identifiers, benchmark records, scoring metadata, source files, and parent-stage associations.

For identifier consistency, each molecular parent and question instance is assigned a unique identifier. We verify that identifiers are non-duplicated, consistently referenced across molecular structures, rendered images, question files, and evaluation metadata, and free of missing associations. For benchmark and scoring alignment, we check that each question record is correctly matched with its corresponding molecular instance, rendered image, answer label, and scoring configuration, ensuring that evaluation scripts operate on the intended benchmark items.

To preserve release integrity, source files and generated benchmark components are verified using content-based checksums to ensure that the released version matches the validated generation outputs. For the parent-aligned diagnostic framework, we further verify that Stage 1, Stage 2, and Stage 3 questions associated with the same molecular parent share the identical molecular context and task-specific annotations. Parent groups with incomplete diagnostic chains or inconsistent stage-level metadata are excluded from the final release.

These release-level checks ensure that SeeChem maintains structural, visual, and evaluation consistency across all benchmark components and supports reliable stage-wise analysis of 3D molecular reasoning.
 \onecolumn
\hypertarget{seechem-appendix-C}{}
\section{Appendix C. Evaluation Protocol}

\subsection{C.1 Evaluation Prompt}

All models are evaluated under a zero-shot multimodal setting without demonstrations or benchmark-specific fine-tuning. For each benchmark item, the evaluation input is constructed from the frozen question payload, which contains the task-specific instruction, question text, and corresponding molecular image. To ensure consistent evaluation across different vision-language models, the original benchmark prompt is preserved without additional task-specific modifications during inference.

SeeChem does not require models to generate intermediate reasoning traces. Instead, models are instructed to return only the final answer in the predefined JSON format. The output constraint is designed to reduce variability caused by different reasoning presentation styles and enables deterministic answer parsing across heterogeneous model families.

For multiple-choice questions, the prompt requires the model to select one option from the provided candidates and return a JSON object containing the selected option label:

\begin{quote}
\small
Choose the correct answer from A, B, C, D.

Return exactly one JSON object:
\texttt{\{"answer": "A"\}}

Do not include explanations.\\
Do not include markdown.\\
Do not wrap the answer in a code block.\\
Do not include any text outside the JSON object.
\end{quote}

For structured-answer questions, the prompt specifies the required JSON schema for the corresponding chemical reasoning task. Models must return a JSON object containing all required fields without additional explanations or formatting.

Figure~\ref{fig:prompt} provides representative examples of the two evaluation prompt formats used in SeeChem, including option-label JSON outputs and schema-constrained structured JSON responses.

\par\medskip\noindent
\begin{minipage}{\linewidth}
\centering
\includegraphics[width=\linewidth]{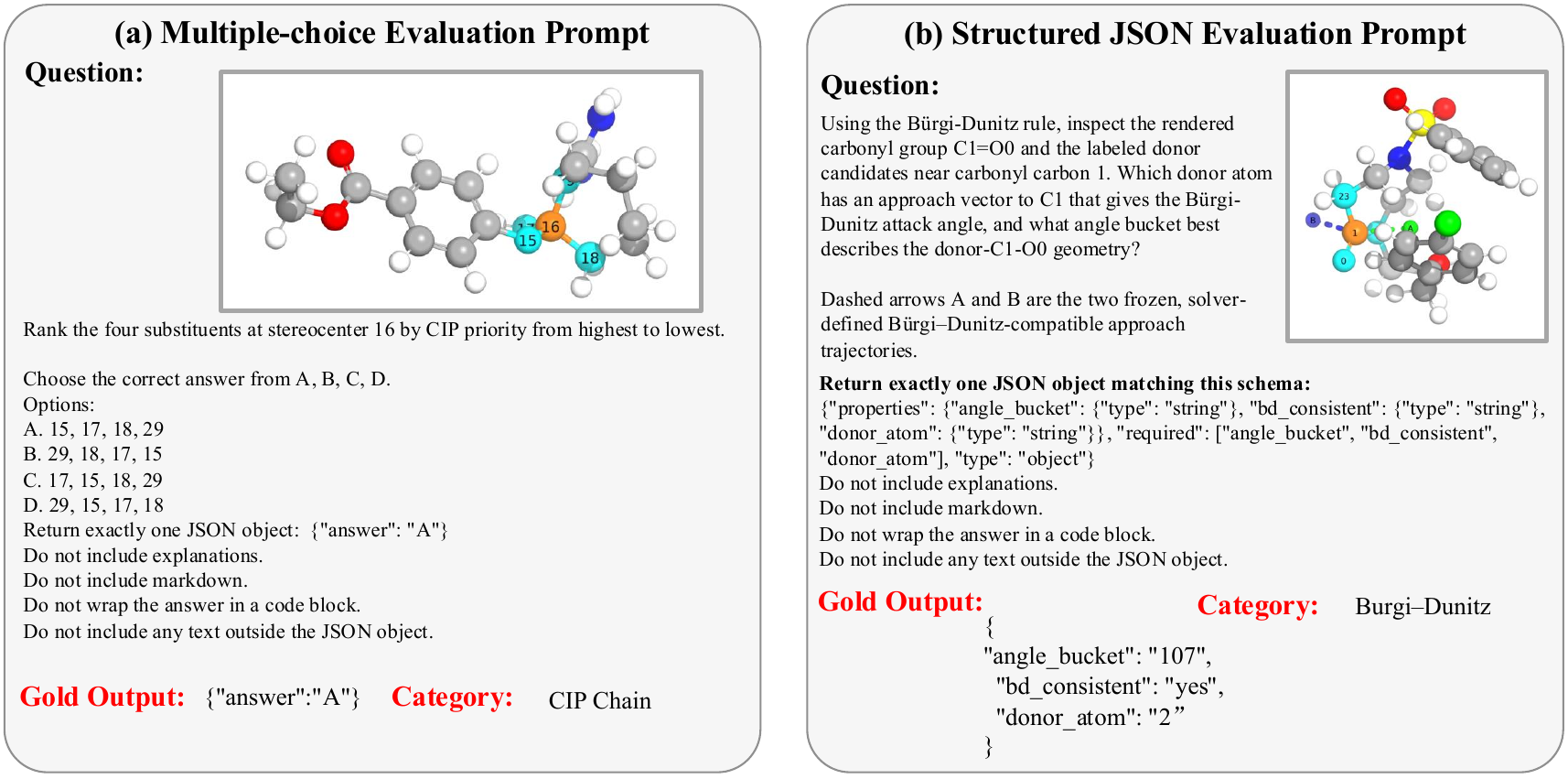}
\captionof{figure}{
Examples of SeeChem evaluation prompt formats.
The benchmark supports both option-label JSON outputs and schema-constrained structured chemical reasoning outputs under deterministic evaluation constraints.
}
\label{fig:prompt}
\end{minipage}
\par\clearpage

\subsection{C.2 Output Format}

SeeChem adopts structured JSON outputs to enable deterministic evaluation across heterogeneous chemical reasoning tasks. According to the question type, each benchmark item specifies a corresponding output schema, requiring models to return only the fields necessary for evaluation. This design avoids ambiguity caused by free-form natural language responses and enables consistent comparison across different vision-language models.

The benchmark supports four output formats: multiple-choice answers, structured chemical fields, closed-set enumeration labels, and atom-level identification. Multiple-choice questions require the model to select one option label from the provided candidates. Structured-answer questions require the model to fill all predefined fields associated with the corresponding chemical reasoning task. Enumeration questions require selecting one label from a predefined candidate set, while atom-identification questions require returning the identifier of the target atom.

All responses must strictly follow the specified JSON format. Additional explanations, markdown formatting, code blocks, or text outside the JSON object are not considered valid outputs.

\par\medskip\noindent
\begin{minipage}{\linewidth}
\centering
\small
\setlength{\tabcolsep}{8pt}
\renewcommand{\arraystretch}{1.08}
\begin{tabularx}{\linewidth}{@{}>{\raggedright\arraybackslash}X>{\raggedright\arraybackslash}X>{\raggedright\arraybackslash}X@{}}
\toprule
\textbf{Output Type}
& \textbf{Example Format}
& \textbf{Evaluation Rule}
\\
\midrule

Multiple Choice
& \texttt{\{"answer":"A"\}}
& Exact option match
\\

Structured JSON
& \texttt{\{field:value,...\}}
& All required fields match
\\

Enum
& \texttt{\{"answer":"label"\}}
& Exact label match
\\

Atom ID
& \texttt{\{"atom\_id":"11"\}}
& Exact identifier match
\\

\bottomrule
\end{tabularx}
\captionof{table}{
Output formats used in SeeChem evaluation.
}
\label{tab:output_format}
\end{minipage}
\par
\subsection{C.3 Inference Settings}

All models are evaluated under the same benchmark protocol. The evaluation uses zero-shot multimodal inference without demonstrations, benchmark-specific fine-tuning, or external chemical tools. Open-source models are evaluated using their official inference pipelines and native multimodal interfaces, while closed-source models are evaluated through their corresponding APIs.

The common inference configuration uses deterministic generation with temperature set to 0.0, top-p set to 1.0, and sampling disabled. The complete inference settings are summarized in Table~\ref{tab:inference_settings}.

\par\medskip\noindent
\begin{minipage}{\linewidth}
\centering
\small
\setlength{\tabcolsep}{8pt}
\renewcommand{\arraystretch}{1.08}
\begin{tabularx}{\linewidth}{@{}>{\raggedright\arraybackslash}X>{\raggedright\arraybackslash}X@{}}
\toprule
\textbf{Setting}
& \textbf{Value}
\\
\midrule

Evaluation setting
& Zero-shot multimodal inference
\\

Demonstrations
& None
\\

Benchmark-specific fine-tuning
& None
\\

Temperature
& 0.0
\\

Top-p
& 1.0
\\

Sampling
& Disabled
\\

Chemical tools
& Disabled
\\

Image input
& Standardized molecular rendering
\\

\bottomrule
\end{tabularx}
\captionof{table}{
Inference settings used for SeeChem evaluation.
}
\label{tab:inference_settings}
\end{minipage}
\par
\clearpage
\subsection{C.4 Parent-aligned Diagnostic Examples}

SeeChem organizes related questions around shared molecular parents to evaluate different reasoning stages under the same molecular context. Figure~\ref{fig:diagnostic_example} presents an example of a parent-aligned diagnostic chain for a Bürgi--Dunitz reasoning task. The same molecular instance is evaluated through three sequential stages: Stage~1 spatial relation identification, Stage~2 chemical-rule application, and Stage~3 integrated chemical reasoning.

By examining the prediction consistency across stages, SeeChem identifies the earliest failed reasoning stage and attributes the final error to the corresponding capability bottleneck. This diagnostic design enables fine-grained analysis of whether model failures originate from spatial perception, chemical-rule application, or the integration of intermediate judgments.

\par\medskip\noindent
\begin{minipage}{\linewidth}
\centering
\includegraphics[width=.92\linewidth,height=.69\textheight,keepaspectratio]{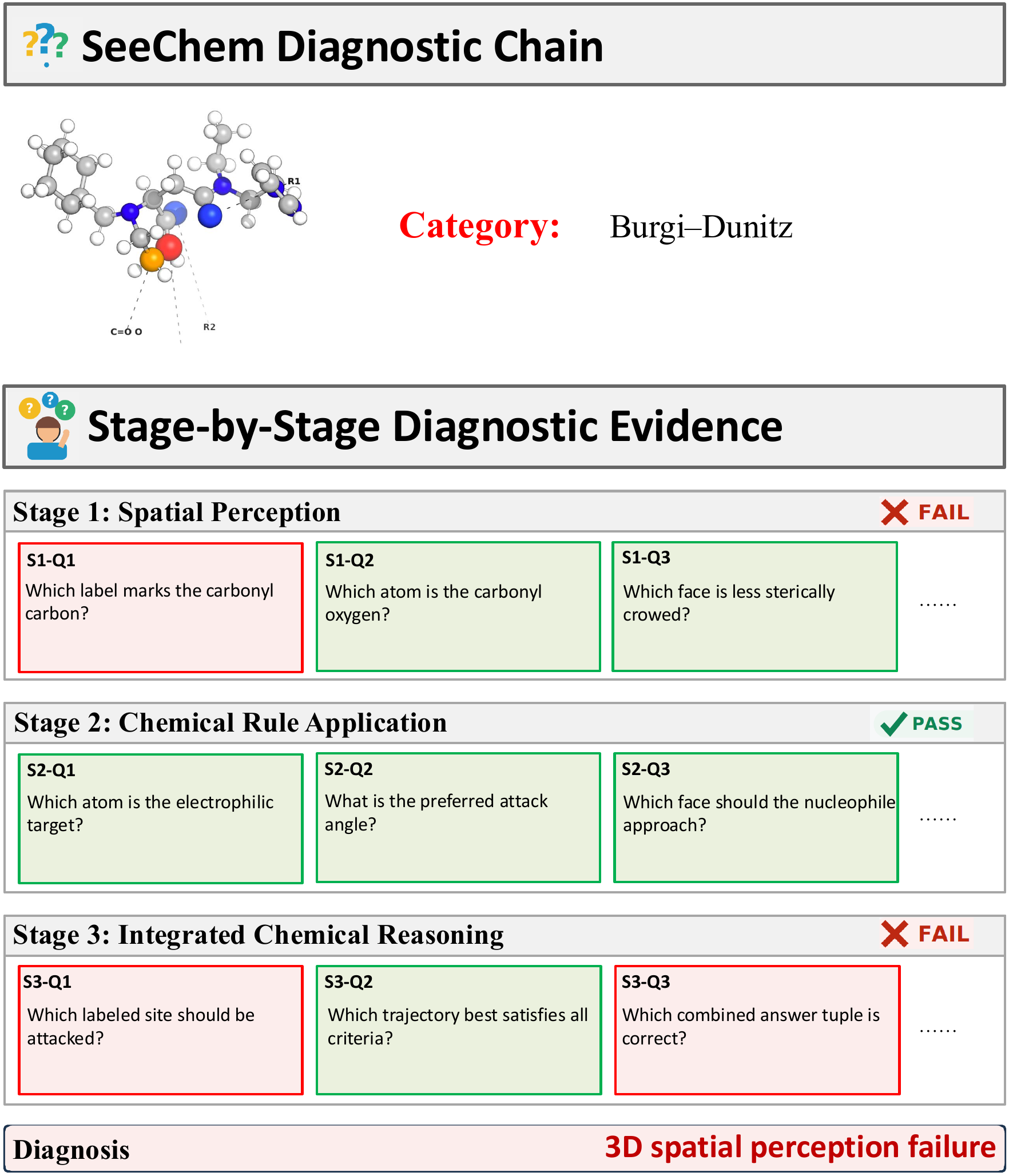}
\captionof{figure}{
Example of a parent-aligned diagnostic chain in SeeChem.
A shared molecular instance is evaluated across Stage~1 spatial relation identification, Stage~2 chemical-rule application, and Stage~3 integrated chemical reasoning.
The earliest failed stage is used to identify the primary reasoning bottleneck.
}
\label{fig:diagnostic_example}
\end{minipage}
\par
 \clearpage
\begin{multicols}{2}
\raggedcolumns
\hypertarget{seechem-appendix-D}{}
\section{Appendix D. Dataset Statistics}
\subsection{D.1 Molecular Parent Statistics}

SeeChem is constructed around 320 molecular parents, each serving as the shared structural basis for parent-aligned diagnostic questions. Table~\ref{tab:parent_statistics} summarizes the distribution of molecular parents across the five chemical tasks. The benchmark covers two complementary task families, including stereochemical reasoning (CIP and Re/Si) and conformational/reaction-geometry reasoning (torsion, E2, and Bürgi--Dunitz geometry).

\par\smallskip\noindent
\begin{minipage}{\columnwidth}
\centering
\small
\setlength{\tabcolsep}{5pt}
\renewcommand{\arraystretch}{1.06}
\begin{tabularx}{\linewidth}{@{}>{\raggedright\arraybackslash}Xrr@{}}
\toprule
\textbf{Task}
& \textbf{Parents}
& \textbf{Fraction}
\\
\midrule

CIP
& 100
& 31.25\%
\\

Re/Si
& 68
& 21.25\%
\\

Torsion
& 56
& 17.50\%
\\

E2
& 60
& 18.75\%
\\

Bürgi--Dunitz
& 36
& 11.25\%
\\

\midrule

Total
& 320
& 100\%
\\

\bottomrule
\end{tabularx}

\captionof{table}{
Distribution of molecular parents across SeeChem tasks.
The benchmark contains 320 molecular parents covering five chemical reasoning tasks.
}
\label{tab:parent_statistics}
\end{minipage}
\par
\subsection{D.2 Task and Stage Distribution}

SeeChem organizes questions according to both chemical task categories and diagnostic reasoning stages. The benchmark contains 5,421 questions across five chemical reasoning tasks, including stereochemical reasoning (CIP priority assignment and Re/Si face assignment) and conformational/reaction-geometry reasoning (torsional geometry, E2 antiperiplanar geometry, and Bürgi--Dunitz attack geometry). Table~\ref{tab:stage_statistics} summarizes the distribution across the three diagnostic stages, while Table~\ref{tab:task_statistics} reports the question distribution among different chemical tasks.

The three stages separately evaluate spatial perception, chemical-rule application, and integrated chemical reasoning. Stage 1 contains 1,580 questions that assess whether models can identify task-relevant spatial relationships from rendered molecular images. Stage 2 contains 2,241 questions that evaluate the application of corresponding chemical rules to perceived structures. Stage 3 contains 1,600 questions that measure whether models can combine intermediate spatial and chemical judgments to reach final conclusions.

\par\smallskip\noindent
\begin{minipage}{\columnwidth}
\centering
\small
\setlength{\tabcolsep}{5pt}
\renewcommand{\arraystretch}{1.06}
\begin{tabularx}{\linewidth}{@{}>{\raggedright\arraybackslash}Xrr@{}}
\toprule
\textbf{Diagnostic Stage}
& \textbf{Questions}
& \textbf{Fraction}
\\
\midrule

Stage 1: Spatial Relation Identification
& 1,580
& 29.15\%
\\

Stage 2: Chemical Rule Application
& 2,241
& 41.34\%
\\

Stage 3: Integrated Chemical Reasoning
& 1,600
& 29.52\%
\\

\midrule

Total
& 5,421
& 100\%
\\

\bottomrule
\end{tabularx}

\captionof{table}{
Distribution of questions across the three diagnostic reasoning stages in SeeChem.
}
\label{tab:stage_statistics}
\end{minipage}
\par

\par\smallskip\noindent
\begin{minipage}{\columnwidth}
\centering
\small
\setlength{\tabcolsep}{5pt}
\renewcommand{\arraystretch}{1.06}
\begin{tabularx}{\linewidth}{@{}>{\raggedright\arraybackslash}Xrr@{}}
\toprule
\textbf{Task}
& \textbf{Questions}
& \textbf{Fraction}
\\
\midrule

CIP Priority Assignment
& 1,467
& 27.06\%
\\

Re/Si Face Assignment
& 1,180
& 21.77\%
\\

Torsional Geometry
& 979
& 18.06\%
\\

E2 Antiperiplanar Geometry
& 1,066
& 19.66\%
\\

B\"urgi--Dunitz Attack Geometry
& 729
& 13.45\%
\\

\midrule

Total
& 5,421
& 100\%
\\

\bottomrule
\end{tabularx}

\captionof{table}{
Distribution of benchmark questions across the five chemical reasoning tasks.
}
\label{tab:task_statistics}
\end{minipage}
\par
\subsection{D.3 Diagnostic Chain Coverage}

SeeChem organizes related questions around shared molecular parents to enable stage-wise diagnosis of 3D chemical reasoning. Each molecular parent serves as the structural basis for multiple questions across the three diagnostic stages, allowing model failures to be localized according to spatial perception, chemical-rule application, and integrated reasoning capabilities.

Table~\ref{tab:chain_statistics} summarizes the coverage of parent-aligned diagnostic chains. All 320 molecular parents are represented across Stage 1, Stage 2, and Stage 3 questions. On average, each molecular parent is associated with 16.94 questions, including 4.94 Stage 1 questions, 7.00 Stage 2 questions, and 5.00 Stage 3 questions. This organization ensures that different reasoning stages are evaluated under a shared molecular and geometric context rather than across independent molecular instances.

\par\smallskip\noindent
\begin{minipage}{\columnwidth}
\centering
\small
\setlength{\tabcolsep}{5pt}
\renewcommand{\arraystretch}{1.06}
\begin{tabularx}{\linewidth}{@{}>{\raggedright\arraybackslash}Xr@{}}
\toprule
\textbf{Statistic}
& \textbf{Value}
\\
\midrule

Total molecular parents
& 320
\\

Parents with Stage 1 questions
& 320
\\

Parents with Stage 2 questions
& 320
\\

Parents with Stage 3 questions
& 320
\\

Average questions per parent
& 16.94
\\

Average Stage 1 questions per parent
& 4.94
\\

Average Stage 2 questions per parent
& 7.00
\\

Average Stage 3 questions per parent
& 5.00
\\

\bottomrule
\end{tabularx}

\captionof{table}{
Coverage statistics of parent-aligned diagnostic chains in SeeChem.
Each molecular parent is associated with questions from all three diagnostic stages.
}
\label{tab:chain_statistics}
\end{minipage}
\par
\subsection{D.4 Question Format Statistics}

SeeChem supports multiple answer formats to accommodate different types of chemical reasoning tasks. While some questions require selecting among predefined chemical conclusions, others require structured outputs containing molecular identifiers or multiple intermediate fields. Table~\ref{tab:format_statistics} summarizes the distribution of evaluation formats in the final benchmark release.

The benchmark contains 2,509 multiple-choice questions, 2,794 structured JSON questions, 91 closed-set enumeration questions, and 27 atom-identification questions. These formats enable consistent evaluation across different reasoning requirements while maintaining strict answer matching criteria.

\par\smallskip\noindent
\begin{minipage}{\columnwidth}
\centering
\small
\setlength{\tabcolsep}{5pt}
\renewcommand{\arraystretch}{1.06}
\begin{tabularx}{\linewidth}{@{}>{\raggedright\arraybackslash}Xr>{\raggedright\arraybackslash}X@{}}
\toprule
\textbf{Evaluation Type}
& \textbf{Questions}
& \textbf{Scoring Method}
\\
\midrule

Multiple Choice
& 2,509
& Option Accuracy
\\

Structured JSON
& 2,794
& Field-level Accuracy
\\

Enum
& 91
& Exact Match
\\

Atom ID
& 27
& Exact Match
\\

\midrule

Total
& 5,421
&
\\

\bottomrule
\end{tabularx}

\captionof{table}{
Distribution of question formats and corresponding evaluation methods in SeeChem.
}
\label{tab:format_statistics}
\end{minipage}
\par
 \hypertarget{seechem-appendix-E}{}
\section{Appendix E. Diagnostic Chain Construction and Earliest-failure Assignment}
\subsection{E.1 Diagnostic Chain Definition}

SeeChem constructs diagnostic chains by grouping questions associated with the same molecular parent and reasoning objective. Unlike independent question evaluation, each molecular parent serves as a shared structural context for multiple questions spanning different diagnostic stages. These aligned questions evaluate progressively different capabilities: spatial relation identification, chemical-rule application, and integrated chemical reasoning.

For a molecular parent $P_i$, a diagnostic chain can be represented as:

\[
P_i \rightarrow
\{Q_i^{(1)}, Q_i^{(2)}, Q_i^{(3)}\},
\]

where $Q_i^{(1)}$, $Q_i^{(2)}$, and $Q_i^{(3)}$ denote Stage 1, Stage 2, and Stage 3 questions associated with the same molecular instance. Stage 1 questions evaluate whether models can recover task-relevant spatial information from rendered molecular images. Stage 2 questions evaluate whether models can apply the corresponding chemical rules based on the identified structures. Stage 3 questions evaluate whether models can integrate intermediate spatial and chemical judgments to reach the final chemical conclusion.

This parent-aligned organization allows SeeChem to analyze not only whether a model fails, but also where the reasoning process first breaks down.
\subsection{E.2 Earliest Failure Rule}

For each valid parent-aligned diagnostic chain, SeeChem assigns the earliest failed reasoning stage as the failure source. The assignment follows the sequential dependency of the three diagnostic stages.

For each chain, record the first stage with an incorrect prediction. A chain with three correct predictions is recorded as fully solved (Table~\ref{tab:frontier_failure}).

This assignment follows the hierarchical reasoning structure of SeeChem. A failure at an earlier stage indicates that subsequent reasoning cannot be reliably established, while a Stage 3 failure after successful Stage 1 and Stage 2 predictions indicates difficulty in integrating intermediate information into a final chemical conclusion.

For diagnostic analysis, stage dependencies are obtained from the parent-aligned question relationships stored in the benchmark metadata. The earliest-failure analysis focuses on valid chains with available stage correspondence and is used to identify the dominant bottlenecks in 3D molecular reasoning.
\subsection{E.3 Case Studies}

To illustrate how SeeChem localizes reasoning failures, we provide representative parent-aligned diagnostic examples. Each case contains multiple questions associated with the same molecular parent and demonstrates how errors can be attributed to different reasoning stages. Figure~\ref{fig:diagnostic_example} shows an example.
 \end{multicols}
\end{document}